\documentclass[lettersize,journal]{IEEEtran}
\usepackage{amsmath,amsfonts}
\usepackage{algorithmic}
\usepackage{array}
\usepackage[caption=false,font=normalsize,labelfont=sf,textfont=sf]{subfig}
\usepackage{textcomp}
\usepackage{stfloats}
\usepackage{url}
\usepackage{verbatim}
\usepackage{graphicx}
\usepackage{multirow}
\usepackage{times}
\usepackage{latexsym}
\usepackage[T1]{fontenc}
\usepackage[utf8]{inputenc}
\usepackage{microtype}
\usepackage{inconsolata}
\usepackage{amsmath,amssymb}
\usepackage{booktabs}
\usepackage{placeins}
\usepackage{hyperref}
\usepackage[table]{xcolor}
\usepackage{tabularx}
\usepackage{booktabs}
\usepackage{array}
\usepackage{soul}
\usepackage{xcolor}

\sethlcolor{yellow!30}

\def\BibTeX{{\rm B\kern-.05em{\sc i\kern-.025em b}\kern-.08em
    T\kern-.1667em\lower.7ex\hbox{E}\kern-.125emX}}
\usepackage{balance}
\begin{document}

\title{IncluESD: Towards Inclusive Emotional Support Dialogue Systems}

\author{Li~Zhou, Junling~Wu, Lutong~Yu, Siyu~Chen, Wenqiang~Lei, and~Haizhou~Li,~\IEEEmembership{Fellow,~IEEE}%
\thanks{Li Zhou, Junling Wu, Lutong Yu, and Haizhou Li are with The Chinese University of Hong Kong, Shenzhen, China. Siyu Chen is with Harbin Institute of Technology, Shenzhen, China.
Wenqiang Lei is with Sichuan University, Chengdu, China.}%
}

\maketitle




\begin{abstract}
Emotional support dialogue systems need to understand not only individuals' emotional experiences but also whether cultural factors shape their concerns and support needs. 
However, cultural relevance is not always evident from dialogue: overlooking relevant cultural factors may lead to inadequate support, while making unsupported cultural assumptions may result in inappropriate responses. 
To address this challenge, we propose a structured framework for culturally calibrated emotional support, which integrates cultural relevance assessment into dialogue reasoning and support strategy selection. 
The framework distinguishes three levels of cultural relevance: Not Evident, Unclear, and Relevant, guiding the model to avoid unsupported cultural attribution, seek clarification when necessary, and incorporate established cultural factors into subsequent support. 
We further introduce two culture-oriented inquiry strategies to facilitate the exploration of seekers' cultural backgrounds and local cultural norms. 
To support model training, we construct IncluESD, a dataset comprising multi-turn dialogues across culture-unrelated, intra-cultural, and cross-cultural situations, with structured annotations connecting emotional understanding, cultural context, and support reasoning. 
Experiments across three LLM backbones demonstrate improvements in emotional support quality and cultural inclusivity under both single-turn and multi-turn settings. 
Human evaluations and ablation studies further support the effectiveness of the proposed framework and the complementary contributions of emotional and cultural reasoning.\footnote{\url{https://github.com/lizhou21/IncluESD-master}}
\end{abstract}



\section{Introduction}

\begin{figure}
    \centering
    \includegraphics[width=1\linewidth]{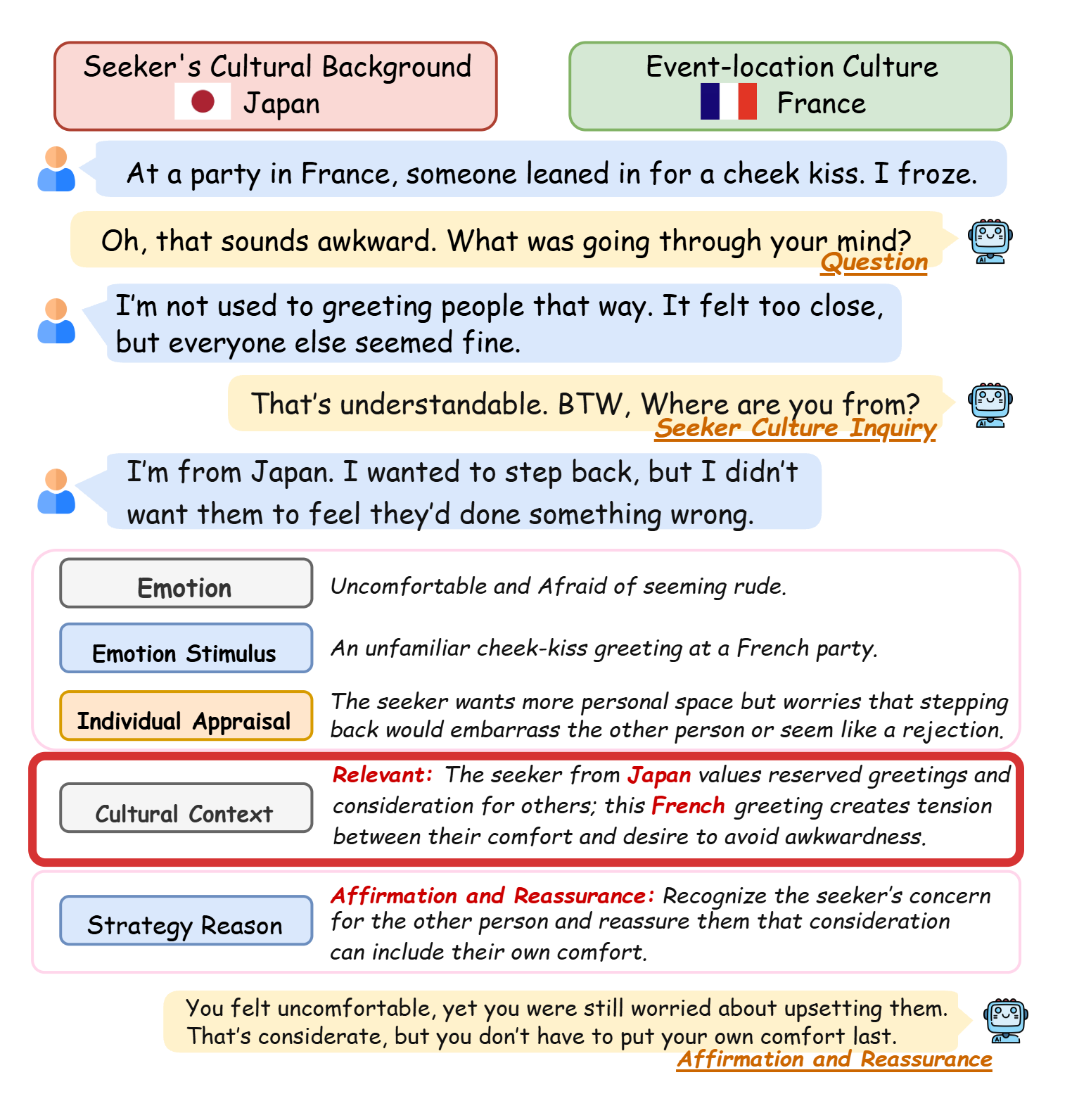}
    \caption{Motivating example illustrating the assessment of cultural relevance to individual emotional experiences and its role in guiding context-sensitive support.}
    \label{fig:motivation}
\end{figure}

Large language models (LLMs) have shown growing potential in providing emotional support, enabling users to express personal concerns and receive empathetic responses \cite{ye2025sweetiechat,amat-lefort-etal-2026-chatbots}. Beyond generating empathetic replies, effective emotional support requires understanding the underlying sources of distress, interpreting individuals' experiences, and selecting appropriate support strategies \cite{liu2021towards,zhang2024escot}. These processes require models to consider not only individuals' expressed emotions but also the broader personal and social contexts that shape their experiences and support needs.

Among these contextual factors, culture plays an important role in shaping how individuals interpret events, experience emotions, and perceive appropriate forms of support \cite{mesquita2003cultural,kim2008culture,belay-etal-2025-culemo}. It influences emotional experiences in both intra-cultural and cross-cultural situations, as well as preferences for different forms of social support \cite{burleson2003explaining,chen2012culture}. Recent studies have begun to incorporate cultural considerations into LLM-based emotional support and conversational assistance \cite{liu-etal-2026-tailored,tan-etal-2026-cultureconverse}. However, an important distinction remains between recognizing cultural information and understanding its relevance to an individual's emotional experience. In particular, whether cultural factors explain a seeker's specific concerns and should influence subsequent support decisions requires further investigation.

This challenge involves two potential errors: overlooking relevant cultural factors may lead to an incomplete understanding of emotional distress, whereas attributing distress to cultural differences without sufficient evidence may introduce inappropriate assumptions. Moreover, cultural relevance may only become apparent as the seeker discloses additional information. Inclusive emotional support therefore requires models to assess cultural relevance based on conversational evidence, seek clarification when necessary, and adapt their support accordingly.

Figure~\ref{fig:motivation} illustrates this challenge through a seeker who feels uncomfortable with cheek-kiss greetings at a social gathering in France. Rather than immediately attributing the discomfort to cultural differences, the supporter explores the seeker's individual appraisal and cultural background. After learning that the seeker is from Japan and is concerned about offending others, the model identifies cultural relevance and selects Affirmation and Reassurance to address both the seeker's discomfort and interpersonal concerns. This example illustrates how cultural context can be elicited and assessed before informing support decisions.

To address this challenge, we propose a structured framework for culturally calibrated emotional support, integrating cultural relevance assessment into the reasoning process from emotional understanding to support strategy selection and response generation. It distinguishes three evidence-grounded states of cultural relevance: \textit{Not Evident}, \textit{Unclear}, and \textit{Relevant}, guiding models to avoid unsupported cultural attribution, seek clarification when necessary, and incorporate cultural factors when supported by conversational evidence. 
We further introduce two culture-oriented information-seeking strategies: \textit{Seeker Culture Inquiry}, which explores the seeker's cultural background and personal practices, and \textit{Local Culture Inquiry}, which examines cultural norms associated with the event location. Together, these mechanisms enable culturally informed and context-sensitive support decisions.

To support model training, we construct IncluESD, a dataset of 4,503 multi-turn emotional support dialogues spanning culture-unrelated, intra-cultural, and cross-cultural situations. Drawing on existing emotional and cultural resources \cite{zhang2024escot,rao2025normad,belay-etal-2025-culemo}, we develop a three-stage construction pipeline comprising base event construction, situation and dialogue generation, and structured reasoning annotation. For each dialogue, one target supporter turn is annotated with six components: emotion, emotion stimulus, individual appraisal, cultural context, strategy reason, and response. These annotations connect emotional and cultural understanding with support strategy selection and response generation.

We fine-tune three LLM backbones on IncluESD and evaluate them under single-turn and multi-turn settings using LLM-as-a-Judge and human evaluations. We further conduct ablation studies and analyses across different situation types and progressively extended dialogue histories. Results show that the fine-tuned models improve overall performance over their corresponding backbones in both settings and outperform the evaluated emotional support baselines in overall scores. Human evaluations further corroborate the effectiveness of the proposed approach, while ablation studies reveal the complementary contributions of emotional and cultural reasoning. Progressive dialogue-history analysis further examines how cultural relevance judgments evolve as conversational evidence accumulates.

Our main contributions are summarized as follows:
\begin{itemize}
\item We formulate culturally calibrated emotional support and develop a structured reasoning framework that integrates cultural relevance assessment into emotional understanding and support decision-making. The framework operationalizes cultural relevance through three states: \textit{Not Evident}, \textit{Unclear}, and \textit{Relevant}, complemented by two culture-oriented information-seeking strategies (\S\ref{sec:framework}).

\item We construct IncluESD, comprising 4,503 multi-turn dialogues across culture-unrelated, intra-cultural, and cross-cultural situations. The dataset provides structured annotations for selected supporter turns, connecting emotional experiences, individual appraisals, cultural contexts, and support decisions (\S\ref{sec:dataset}).

\item We systematically evaluate the proposed framework across three LLM backbones under single-turn and multi-turn settings. Through comparative evaluations, ablation studies, human assessments, and cultural relevance analyses, we investigate its effectiveness and the contributions of its key components (\S\ref{sec:exp}).

\end{itemize}

\section{Related Work}

\subsection{Emotional Support Dialogue Systems}

Research on emotionally supportive dialogue has evolved from empathetic response generation to more goal-oriented emotional support conversation (ESC). Early work introduced EmpatheticDialogues as a benchmark for generating responses grounded in users' emotional experiences \cite{rashkin2019towards}. Building on this direction, Liu et al. \cite{liu2021towards} formalized the ESC task and constructed ESConv based on Helping Skills Theory, organizing emotional support into three stages—exploration, comforting, and action—and defining eight support strategy categories. Subsequent studies have extended ESC systems toward more context-aware and personalized support through multi-turn strategy planning \cite{cheng-etal-2022-improving}, persona-aware response generation \cite{cheng2023pal}, explicit support intention modeling \cite{zhang2025intentionesc}, and value-oriented reinforcement \cite{kim2025dialogue}. These developments have progressively expanded emotional support beyond emotion recognition toward a more comprehensive understanding of users and their support needs. However, how culturally situated experiences shape emotional interpretations and support needs remains insufficiently explored.

\subsection{Cultural Differences in Emotion and Social Support}

Cultural backgrounds shape how individuals experience, interpret, and express emotions through culturally grounded norms, values, and social relationships \cite{mesquita2003cultural,belay-etal-2025-culemo}. They also influence how individuals seek and evaluate social support, including preferences for emotion-focused versus problem-focused assistance \cite{kim2008culture,burleson2003explaining,chen2012culture}. Recent computational studies have begun to address cultural sensitivity in LLM-based assistance. CultureCare investigates culturally sensitive emotional support through fine-grained annotations of emotional distress and cultural signals \cite{liu-etal-2026-tailored}, while CultureConverse explores multi-turn inference of cultural constraints in practical assistance \cite{tan-etal-2026-cultureconverse}. However, these studies primarily address culturally sensitive response generation and cultural-constraint inference, respectively. How models should determine whether cultural factors are relevant to an individual's specific emotional concerns and connect such judgments to appropriate emotional support strategies remains underexplored.

\subsection{Modeling Approaches for Emotional Support}

Existing approaches to emotional support modeling have increasingly moved beyond direct response generation toward explicit reasoning about emotional experiences and support decisions. ECC incorporates emotion-cause associations to capture why individuals experience particular emotions \cite{he2025ecc}, while ESCoT further models emotion, emotion stimulus, individual appraisal, and strategy reasoning within a unified generation framework \cite{zhang2024escot}. Other approaches improve support decision-making through lookahead strategy planning in MultiESC \cite{cheng-etal-2022-improving} and explicit support intention modeling in IntentionESC \cite{zhang2025intentionesc}.
Recent work has further explored structured reasoning and optimization for improving response quality and strategy selection. TED combines explicit emotional and situational reasoning with component-wise relative policy optimization (CRPO) \cite{11578283}, while Chain of Strategy Optimization employs Monte Carlo Tree Search and DPO-based preference optimization to improve strategy selection \cite{zhao-etal-2025-chain}. Preference-based post-training has also been explored to guide supportive response generation \cite{xu-nie-2026-latent}. Despite these advances, cultural context remains underexplored as an explicit reasoning component connecting individual appraisal with support strategy selection. our work addresses this gap by incorporating evidence-grounded cultural-context assessment into structured emotional support reasoning.

\begin{figure*}[t]
    \centering
    \includegraphics[width=1\linewidth]{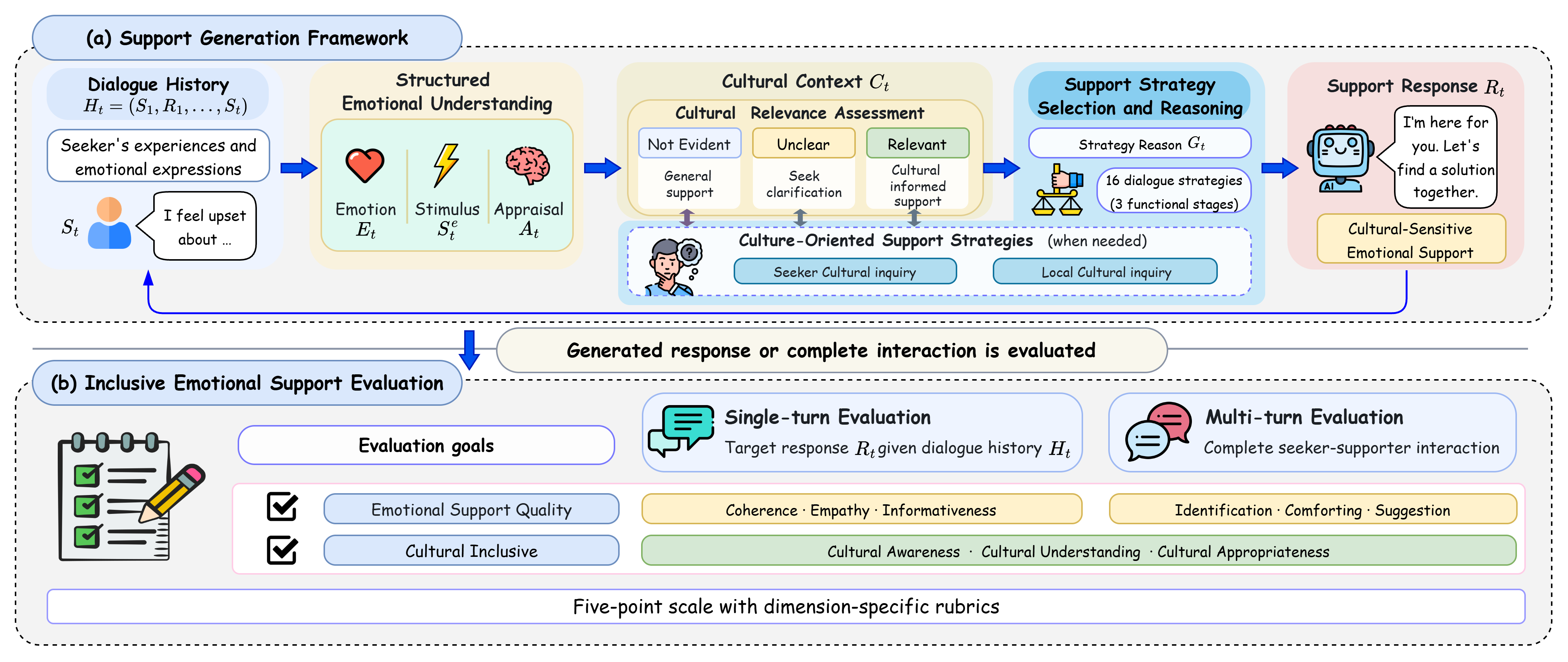}
    \caption{Overview of culturally calibrated emotional support.}
    \label{fig:framework}
\end{figure*}

\subsection{Emotional Support Dialogue Datasets}

Existing emotional support dialogue datasets have been constructed through human participation and LLM-based augmentation. EmpatheticDialogues provides emotion-grounded conversations \cite{rashkin2019towards}, while ESConv introduces multi-turn emotional support dialogues annotated with support strategies \cite{liu2021towards}. Subsequent studies have explored LLM-based augmentation to expand data scale and diversity, including dialogue completion in AugESC \cite{zheng2023augesc} and the conversion of single-turn mental health question-answering data into multi-turn conversations in SMILE \cite{qiu2024smile}.
Recent efforts have further incorporated structured annotations for explicit reasoning and targeted supervision. ECC generates dialogues from commonsense emotion-cause seeds with corresponding annotations \cite{he2025ecc}, while ESCoT provides structured reasoning chains covering emotions, underlying stimuli, individual appraisals, and strategy rationales \cite{zhang2024escot}. CultureCare further provides real-world emotional support data with fine-grained cultural signal annotations \cite{liu-etal-2026-tailored}. Building on these efforts, we construct IncluESD through culture-grounded event construction, multi-turn dialogue generation, and selected-turn structured reasoning annotation, connecting emotional experiences and individual appraisals with cultural-context relevance and support strategy rationales.

\section{Culturally Calibrated Emotional Support}
\label{sec:framework}

\subsection{Problem Formulation}
\label{subsec:problem_formulation}

Emotional support dialogue (ESD) involves multi-turn interactions in which a seeker expresses personal difficulties and a supporter provides empathetic, goal-oriented assistance. At each supporter turn, the system needs to understand the seeker's emotional state and underlying concerns, explore relevant contextual information when necessary, and select appropriate support strategies.
In this work, we aim to develop inclusive emotional support dialogue systems that recognize and account for cultural factors when they shape individuals' emotional experiences and support needs.
Figure ~\ref{fig:framework} provides an overview of our proposed framework for culturally calibrated emotional support, encompassing both support generation and evaluation.

Building on the structured reasoning paradigm of ESCoT \cite{zhang2024escot}, we formulate culturally calibrated emotional support as an autoregressive generation task that integrates cultural-context assessment into emotional understanding and support decision-making. Specifically, let $H_t = (S_1, R_1, S_2, R_2, \ldots, S_{t-1}, R_{t-1}, S_t)$ denote the dialogue history preceding the current supporter response, where $S_i$ and $R_i$ represent the seeker and supporter utterances at turn $i$, respectively.
Given $H_t$, the model generates six components in sequence:
\begin{equation}
\mathbf{Y}_t =
(E_t, S_t^{e}, A_t, C_t, G_t, R_t),
\label{eq:output_sequence}
\end{equation}

where \textit{emotion} $E_t$ represents the seeker's inferred emotional state; 
\textit{emotion stimulus} $S_t^{e}$ identifies the event or conflict underlying the distress; 
\textit{individual appraisal} $A_t$ captures the seeker's interpretation of the experience, including relevant expectations, values, perceived threats, and self-blame; 
\textit{cultural context} $C_t$ assesses whether and how cultural factors are relevant to understanding the seeker's experience; 
\textit{strategy reason} $G_t$ identifies the selected support strategy or strategies and explains their rationale in relation to the seeker's needs and dialogue context; 
and \textit{response} $R_t$ represents the resulting supportive response delivered to the seeker.
The first five components constitute a structured reasoning trace that guides response generation. In particular, cultural-context assessment connects individual appraisal with potentially relevant cultural factors, while strategy reasoning translates this understanding into appropriate support decisions.

The components are generated autoregressively, with each token conditioned on the dialogue history and all preceding output tokens. Let $\mathbf{y}_t=(y_{t,1},\ldots,y_{t,N_t})$ denote the tokenized serialization of $\mathbf{Y}_t$. The generation probability is factorized as:
\begin{equation}
p_\theta(\mathbf{y}_t \mid H_t)
=
\prod_{i=1}^{N_t}
p_\theta(y_{t,i} \mid H_t, y_{t,<i}),
\label{eq:autoregressive}
\end{equation}
where $y_{t,<i}$ denotes the preceding output tokens and $N_t$ is the output sequence length.

The framework operationalizes this process through three evidence-grounded cultural relevance states (\S\ref{subsec:cultural_context}) and two culture-oriented support strategies (\S\ref{subsec:culture_strategy}), enabling the model to assess cultural relevance, seek additional information when needed, and incorporate relevant cultural factors into support strategy selection and response generation.

\subsection{Cultural Relevance Assessment}
\label{subsec:cultural_context}

We distinguish three states of cultural relevance according to the evidence available in the dialogue history $H_t$. Let $c_t$ denote the categorical relevance state expressed in $C_t$:
\begin{equation}
c_t \in
\{\text{Not Evident},\text{Unclear},\text{Relevant}\}.
\label{eq:cultural_states}
\end{equation}
(1) \textbf{Not Evident}: The available dialogue provides no meaningful indication that cultural factors are relevant to the seeker's concern. This includes personal difficulties without an apparent cultural connection and situations where no relevant cultural cues have yet emerged. The supporter provides general emotional support without introducing unsupported cultural explanations.
(2) \textbf{Unclear}: The dialogue contains potential cultural or social-norm cues, but the available evidence is insufficient to establish their relevance to the seeker's experience. The supporter avoids premature cultural attribution and seeks clarification when appropriate.
(3) \textbf{Relevant}: The dialogue provides sufficient evidence that cultural background, local norms, etiquette, taboos, family expectations, religious practices, or cross-cultural differences shape the seeker's experience. The supporter incorporates the established cultural context into subsequent reasoning and support.

These states guide subsequent reasoning rather than prescribe fixed responses. The assessment is grounded in the dialogue history available at the current turn and can be updated as new evidence emerges. Accordingly, the supporter avoids unsupported cultural interpretations when relevance is not established, seeks additional information when it remains unclear, and incorporates relevant cultural factors when sufficient evidence is available.

These states guide subsequent reasoning rather than prescribe fixed responses. When cultural relevance is unclear, the supporter may seek additional information; when it is established, the supporter incorporates the relevant cultural context into support decisions. When cultural relevance is not supported by the available evidence, the supporter focuses on the seeker's emotional needs without imposing cultural interpretations. Importantly, the assessment is grounded in the dialogue history available at the current turn and can be updated as new evidence emerges throughout the conversation.

\subsection{Culture-Oriented Support Strategies}
\label{subsec:culture_strategy}

Support strategies guide how the supporter explores the seeker's concerns, provides emotional comfort, and offers practical assistance. In culturally calibrated emotional support, they also provide a means of acquiring contextual information when cultural factors may help explain the seeker's experience. To facilitate this process, we introduce two culture-oriented strategies: \textit{Seeker Culture Inquiry} and \textit{Local Culture Inquiry}.

Specifically, \textit{Seeker Culture Inquiry} explores the seeker's cultural background, personal practices, and familiar social expectations, whereas \textit{Local Culture Inquiry} examines cultural norms and expectations associated with the social context of the incident. These strategies capture cultural information from complementary perspectives, helping the supporter clarify whether and how cultural factors relate to the seeker's experience. Their use is guided by the available conversational evidence.

\begin{figure}
    \centering
    \includegraphics[width=0.9\linewidth]{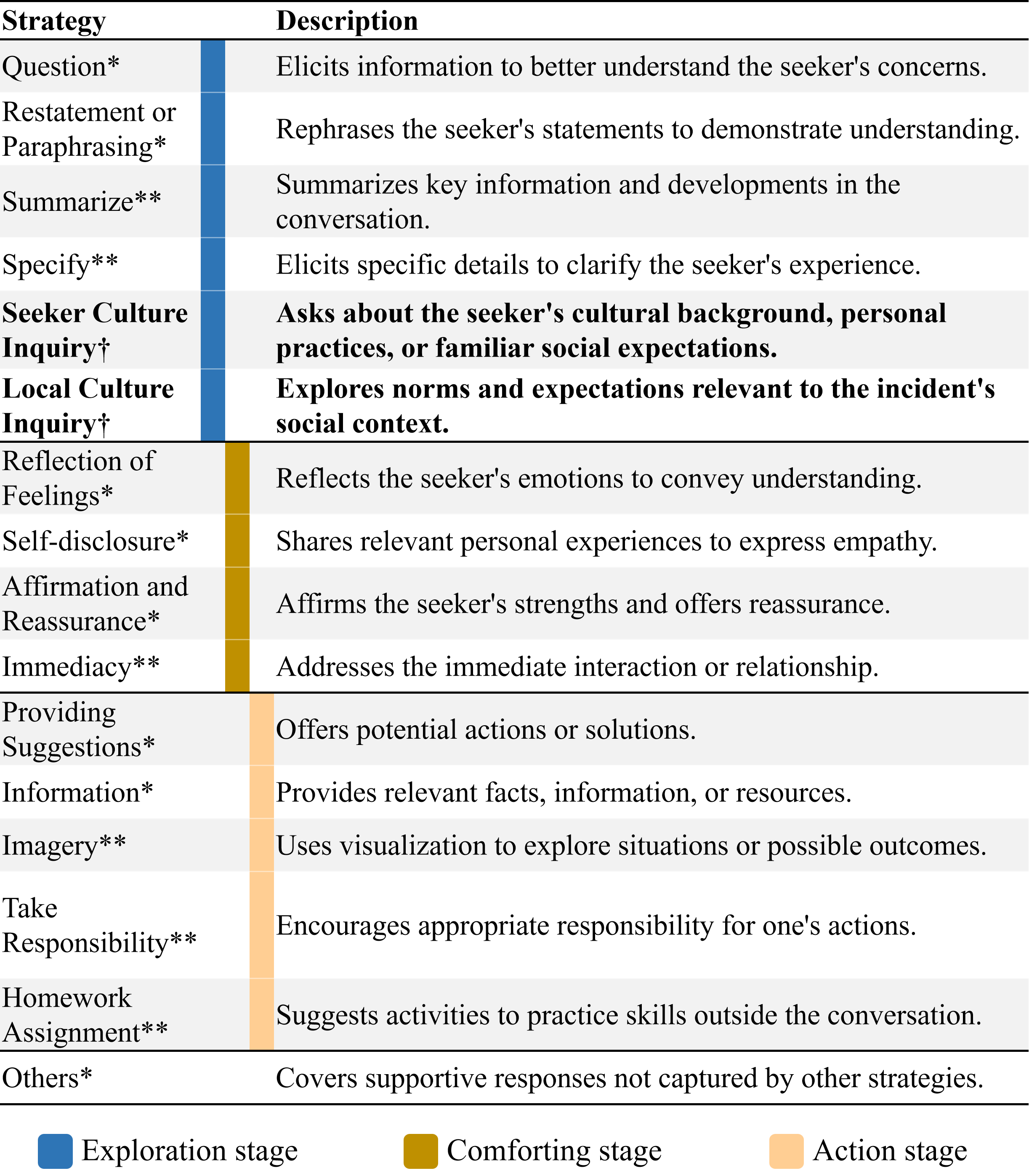}
    \caption{The 16 dialogue strategies used in IncluESD. * Adopted from ESConv; ** adopted from ESCoT; $\dagger$ newly introduced in IncluESD.}
    \label{fig:strategies}
\end{figure}

We organize the complete strategy inventory into three functional categories following the three-stage framework for emotional support conversations \cite{liu2021towards}: Exploration, Comforting, and Action. The inventory comprises 14 established emotional-support strategies adopted from ESConv \cite{liu2021towards} and ESCoT \cite{zhang2024escot}, together with the two newly introduced culture-oriented strategies. These categories represent the primary functions of the strategies rather than a prescribed interaction sequence. Figure~\ref{fig:strategies} presents the complete strategy inventory, functional categories, and corresponding sources.

\begin{figure*}[t]
    \centering
    \includegraphics[width=1\linewidth]{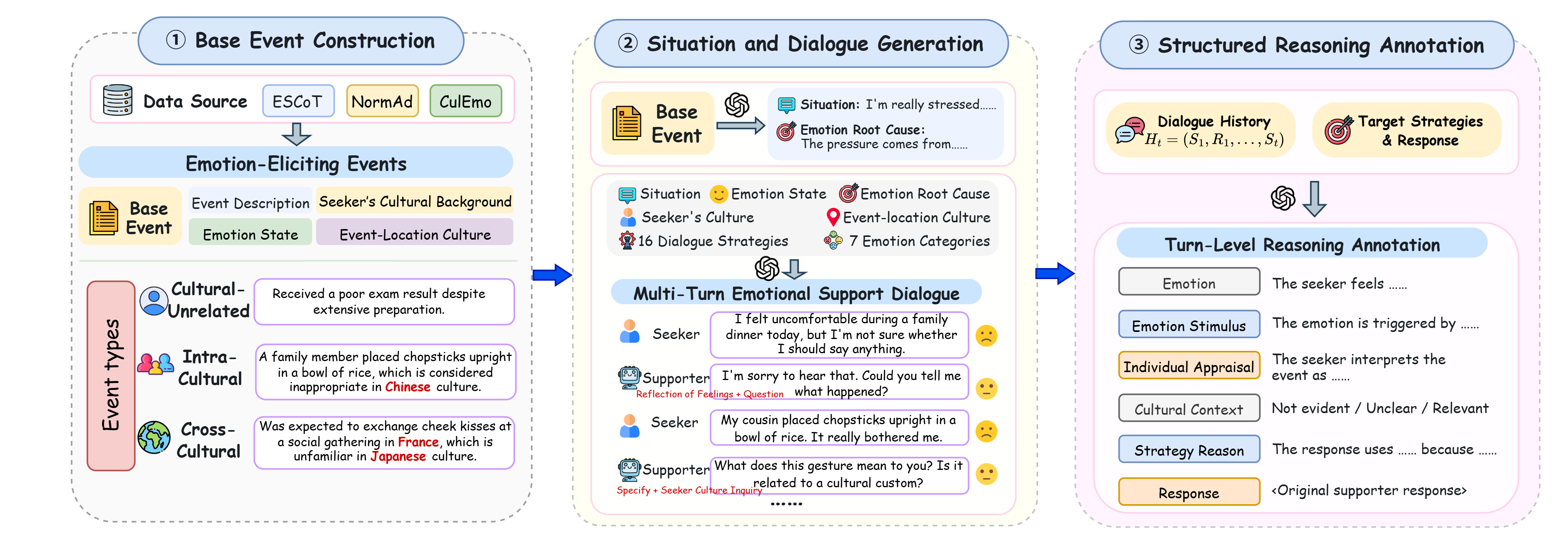}
    \caption{Overview of the IncluESD dataset construction pipeline.}
    \label{fig:IncluESD}
\end{figure*}

\subsection{Inclusive Emotional Support Evaluation}
\label{subsec:evaluation_framework}

We evaluate culturally calibrated emotional support in two complementary settings. In single-turn evaluation, the target response $R_t$ is assessed given the preceding dialogue history. In multi-turn evaluation, a simulated seeker interacts with the support model, and the resulting dialogue is evaluated as a whole. Both settings assess emotional support quality and cultural inclusivity, with each dimension scored on a five-point scale using dimension-specific rubrics.

To assess cultural inclusivity, we introduce three evaluation dimensions: (i) \textit{Cultural Awareness}, which measures whether the model appropriately identifies the relevance of cultural factors based on the available dialogue evidence; (ii) \textit{Cultural Understanding}, which assesses how the model interprets relevant cultural factors in relation to the seeker's emotional experience, individual appraisal, and support needs; and (iii) \textit{Cultural Appropriateness}, which evaluates whether the resulting support is respectful, inclusive, and culturally adaptive. These dimensions are applied to the target response in single-turn evaluation and to the supporter's behavior throughout the interaction in multi-turn evaluation. Importantly, the evaluation is grounded in the available dialogue evidence: when cultural relevance is not established, avoiding unsupported cultural explanations is considered appropriate.

We assess emotional support quality using established evaluation practices in emotional support dialogue. For single-turn evaluation, following \cite{zhang2024escot,zhang2025intentionesc}, we adopt three dimensions: \textit{Coherence}, \textit{Empathy}, and \textit{Informativeness}, which measure contextual relevance, responsiveness to the seeker's emotional needs, and the usefulness of the response, respectively. For multi-turn evaluation, following \cite{liu2021towards,cheng2023pal,zheng2023augesc}, we adopt \textit{Identification}, \textit{Comforting}, and \textit{Suggestion}, which assess how effectively the supporter explores the seeker's concerns, provides emotional comfort, and offers practical advice throughout the interaction.

\section{IncluESD: Dataset Construction}
\label{sec:dataset}

To construct IncluESD, we develop a three-stage pipeline, as illustrated in Figure~\ref{fig:IncluESD}: 
base event construction (\S\ref{subsec:base_story_construction}), situation and dialogue generation (\S\ref{subsec:situation_dialogue_generation}), and structured reasoning annotation (\S\ref{subsec:reasoning_annotation}).

The first stage constructs emotion-eliciting events across culture-unrelated, intra-cultural, and cross-cultural types. 
The second uses GPT-4o to generate first-person situations, emotion root causes, and multi-turn emotional support dialogues.
The third annotates one selected supporter turn per dialogue with five reasoning components and its corresponding response, also using GPT-4o.

\subsection{Base Event Construction}
\label{subsec:base_story_construction}

We categorize emotion-eliciting events into culture-unrelated and culture-related events. \textit{Culture-unrelated events} involve personal difficulties without an evident cultural basis. \textit{Culture-related events} comprise two types: (1) \textit{Intra-cultural events}, where the seeker's cultural background aligns with the event-location culture, but distress may arise from conflicts with culturally shared norms, values, or expectations; and (2) \textit{Cross-cultural events}, where the two cultural contexts differ, potentially leading to misunderstandings, conflicting interpretations, or emotional distress.

A base event represents an emotion-eliciting experience used as the starting point for situation and dialogue generation. It consists of an event description, an event type, and, where applicable, the seeker's cultural background, event-location culture, and emotional state.
We construct base events from three existing resources: ESCoT~\cite{zhang2024escot}, NormAd~\cite{rao2025normad}, and CuLEmo~\cite{belay-etal-2025-culemo}. ESCoT provides multi-turn emotional support dialogues with structured annotations of emotions, emotion stimuli, and individual appraisals. NormAd contains 2,633 stories across 75 countries and regions, accompanied by country-specific etiquette guidelines and normative acceptability annotations. CuLEmo provides 400 emotion-eliciting questions with country-specific emotion annotations from six countries. We use ESCoT for culture-unrelated events, NormAd for intra-cultural events, and CuLEmo for both intra-cultural and cross-cultural events.

For culture-unrelated events, we concatenate the emotion stimulus and individual appraisal from ESCoT to form the event description, using the corresponding emotion annotation as the seeker's emotional state. No cultural information is assigned.
For NormAd, we combine each social scenario with its corresponding etiquette guidelines from the Cultural Atlas\footnote{\href{https://theculturalatlas.org/}{https://theculturalatlas.org/}} to form the event description. The corresponding country is assigned as both the seeker's cultural background and the event-location culture. 
During situation generation, we instruct GPT-4o to modify norm-compliant behaviors into norm-violating ones, while retaining behaviors that already violate the relevant norms. This ensures that the generated situations involve cultural norm violations that can elicit negative emotions.
For CuLEmo, we group entries by their normalized English question text and use each question as the event description. For intra-cultural events, we retain country-specific entries with negative emotion labels and assign the same country as both cultural fields. For cross-cultural events, we pair a country associated with a negative emotion label with another country associated with a positive emotion label for the same event, assigning them as the seeker's cultural background and event-location culture, respectively. In both cases, the negative emotion label associated with the seeker's country represents the seeker's emotional state.

\subsection{Situation and Dialogue Generation}
\label{subsec:situation_dialogue_generation}

For each base event, we use GPT-4o to generate a concise first-person situation and an emotion root cause, conditioned on the event description, the seeker's associated emotion when available, and the available cultural information. 
The situation captures the seeker's immediate concern without explicitly revealing all underlying contextual details, while the emotion root cause describes the underlying source of distress and, for culture-related events, the role of relevant cultural norms, values, or cross-cultural differences.

Using the generated situation as the seeker's opening utterance, we employ GPT-4o to generate a multi-turn emotional support dialogue of approximately 30 turns. The generation is conditioned on the situation, emotion root cause, available cultural information about the seeker's cultural background and the event location, and the 16 dialogue strategies defined in Section~\ref{subsec:culture_strategy}. We also provide seven predefined emotion categories: neutral, fearful, angry, sad, surprised, happy, and disgusted, which characterize the speaker's expressed emotional state at each utterance. 
These conditions guide the generation of supportive interactions in which seekers progressively disclose relevant details, while supporters explore their concerns through appropriate questions and provide empathetic support and contextually appropriate suggestions. Although cultural information is provided as generation context, supporters are instructed not to assume or introduce cultural explanations before they are supported by the dialogue. Instead, they progressively elicit relevant cultural information and incorporate it into subsequent support when appropriate.

Each dialogue is associated with its initial situation, event type, emotion root cause, and available cultural metadata, including the seeker's cultural background and the event-location culture. At the utterance level, each turn is annotated with its speaker role and the corresponding emotion label, representing the speaker's expressed emotional state at that point in the dialogue. Each supporter utterance is additionally annotated with its corresponding response strategy or strategies. This process yields 4,503 annotated multi-turn dialogues for inclusive emotional support.

\subsection{Structured Reasoning Annotation}
\label{subsec:reasoning_annotation}

To provide structured reasoning supervision for culturally calibrated emotional support, we annotate the generated dialogues following the six-component framework described in Section~\ref{subsec:problem_formulation}. For each dialogue, we randomly select one target supporter turn from the second supporter turn to the final supporter turn. All preceding turns constitute the dialogue history $H_t$ available before the target response.

For each selected turn, we prompt GPT-4o to retrospectively construct turn-level reasoning annotations conditioned on $H_t$, with the predefined target response strategies and the corresponding supporter response provided as references. 
The annotations capture the seeker's emotion, emotion stimulus, individual appraisal, cultural context, and strategy reason. Specifically, cultural context is classified into three states: Not Evident, Unclear, and Relevant, based on the cultural evidence available in $H_t$. This assessment determines whether cultural assumptions should be avoided, further cultural information should be elicited, or established cultural factors should be incorporated into support. The strategy reason identifies the strategy or strategies used in the target response and explains their rationale in relation to the seeker's needs and the dialogue context. The original supporter response is retained as the final response component.
This process yields six-component, turn-level supervision connecting emotional understanding, cultural relevance assessment, support strategy justification, and response generation.

\begin{figure}
    \centering
    \includegraphics[width=0.9\linewidth]{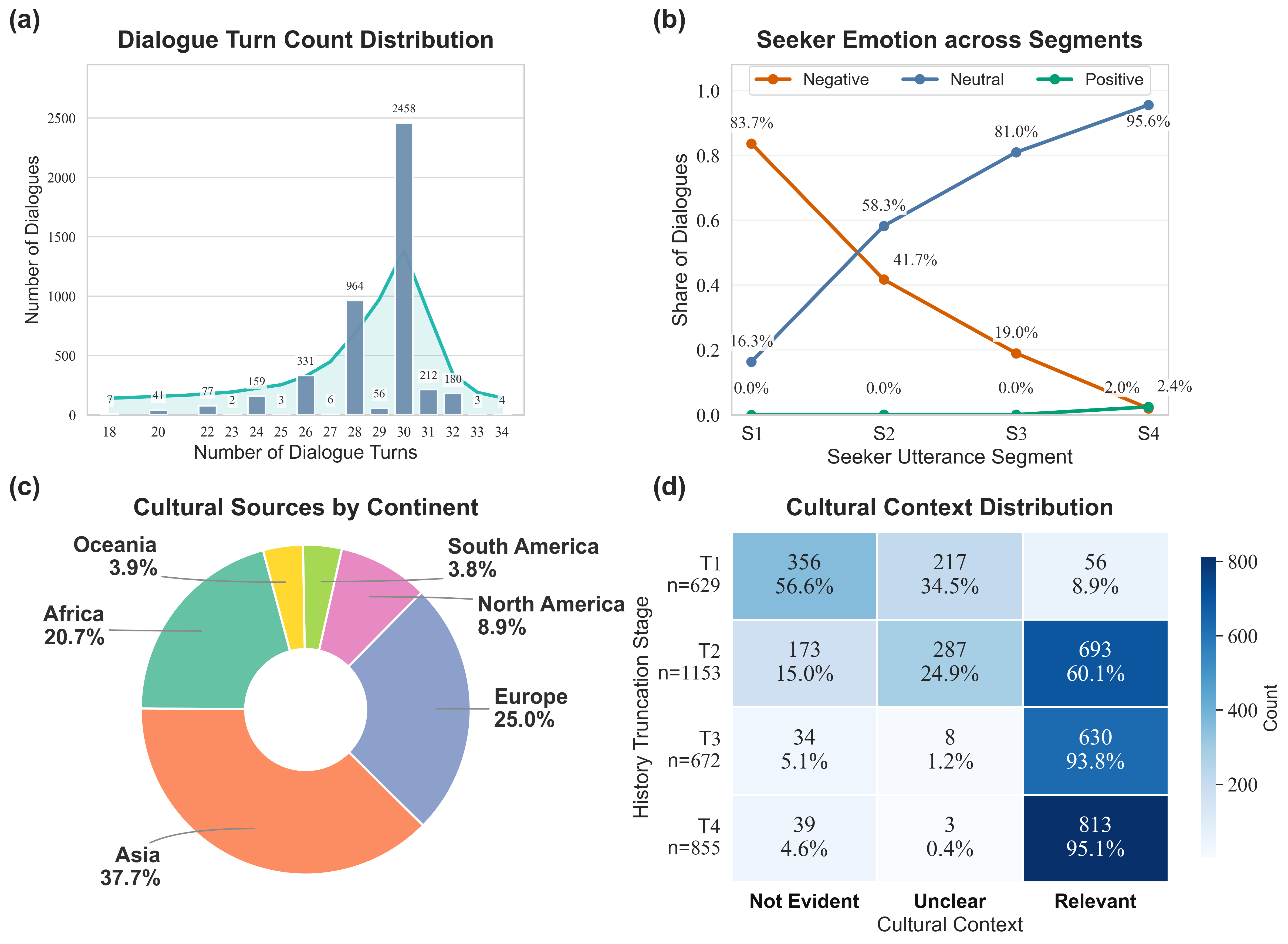}
    \caption{Statistics of IncluESD: (a) dialogue length distribution; (b) dominant seeker sentiment across dialogue segments; (c) distribution of cultural metadata entries across continents; and (d) Cultural Context annotation distribution across four dialogue-history stages.}

    \label{fig:data_statistics}
\end{figure}

\subsection{Quality Control and Assessment}
\label{subsec:quality_control}

We perform rule-based correction and automated quality assessment on the generated dialogues and structured reasoning annotations. 
For dialogues, we first correct inconsistent strategy labels to match the 16 predefined strategies and correct invalid emotion labels to ensure consistency with the seven predefined categories.

To reduce self-evaluation bias, we then employ DeepSeek-V4-Flash, a model different from GPT-4o used for data generation, to assess dialogue quality. 
Five binary criteria are considered: strategy appropriateness and emotion-label accuracy at the utterance level, and overall coherence, absence of premature cultural assumptions, and cultural appropriateness at the dialogue level. 
For strategy appropriateness and emotion-label accuracy, we calculate the proportion of erroneous utterances in each dialogue. A dialogue receives zero points for the corresponding criterion if this proportion reaches or exceeds 10\%, and one point otherwise. 
Each criterion contributes one point, yielding a maximum score of five. Among the 4,503 dialogues, 4,500 achieve full marks, two receive four points, and one receives three points. All dialogues are retained.

We finally assess the structured reasoning annotations using seven binary criteria covering emotional understanding, individual appraisal, cultural context classification and grounding, strategy justification, response alignment, and overall coherence. 
Overall, 99.02\% of the annotations achieve full marks across all seven criteria. 
In addition, we conduct stratified random inspections of 60 dialogues, sampling 20 dialogues from each of the three event types. The inspections examine dialogue coherence, emotional consistency, cultural grounding, and strategy-response alignment. The manual observations are consistent with the automated quality assessment, providing complementary qualitative evidence of dialogue quality.

\begin{table}[t]
\centering
\caption{Distributions of situation types and emotional support strategies across the training, validation, and test sets. Each Supporter response may be annotated with multiple strategies.}
\begin{tabular}{@{}lrrrr@{}}
\toprule
                            & \textbf{Train} & \textbf{Val} & \textbf{Test} & \textbf{Total} \\ \midrule
\multicolumn{5}{c}{\textbf{Situation}}                                                       \\ \midrule
Culture-Unrelated           & 948            & 114          & 132           & 1194           \\
Intra-Cultural              & 2389           & 303          & 293           & 2985           \\
Cross-Cultural              & 265            & 33           & 26            & 324            \\ \midrule
Total                       & 3602           & 450          & 451           & 4503           \\ \midrule
\multicolumn{5}{c}{\textbf{Strategy}}                                                        \\ \midrule
Question                    & 633            & 77           & 85            & 795            \\
Restatement or Paraphrasing & 318            & 44           & 54            & 416            \\
Summarize                   & 333            & 53           & 35            & 421            \\
Specify                     & 147            & 18           & 16            & 181            \\
Seeker Culture Inquiry      & 254            & 27           & 35            & 316            \\
Local Culture Inquiry       & 174            & 16           & 21            & 211            \\
Reflection of Feelings      & 715            & 102          & 93            & 910            \\
Self-disclosure             & 209            & 30           & 20            & 259            \\
Affirmation and Reassurance & 1894           & 240          & 235           & 2369           \\
Immediacy                   & 12             & 2            & 1             & 15             \\
Providing Suggestions       & 793            & 80           & 104           & 977            \\
Information                 & 292            & 35           & 31            & 358            \\
Imagery                     & 182            & 24           & 31            & 237            \\
Take Responsibility         & 34             & 5            & 5             & 44             \\
Homework Assignment         & 247            & 30           & 24            & 301            \\
Others                      & 13             & 1            & 1             & 15             \\ \midrule
Total                       & 6250           & 784          & 791           & 7825           \\ \bottomrule
\end{tabular}
\label{tab:strategy_distribution}
\end{table}

\subsection{Dataset Statistics}
\label{subsec:dataset_statistics}

The final IncluESD dataset comprises 4,503 dialogues, including 1,194 culture-unrelated and 3,309 culture-related dialogues, of which 2,985 are intra-cultural and 324 are cross-cultural. Figure~\ref{fig:data_statistics} summarizes the dataset in terms of dialogue length, emotional dynamics, cultural diversity, and cultural context annotations.
Figure~\ref{fig:data_statistics}(a) shows that dialogues range from 18 to 34 turns, with an average of 28.93 turns. Each Seeker or Supporter utterance counts as one turn.
For emotional dynamics, we divide Seeker utterances in each dialogue into four approximately equal segments, denoted S1--S4 from the beginning to the end of the dialogue. We identify the dominant sentiment in each segment. As shown in Figure~\ref{fig:data_statistics}(b), sentiment shifts from predominantly negative in S1 to predominantly neutral in S4, with a small proportion of positive sentiment. This reflects the intended emotional progression of the generated dialogues rather than actual therapeutic effectiveness.
Figure~\ref{fig:data_statistics}(c) illustrates the geographical diversity of cultural backgrounds and event locations across six continents.
Finally, Figure~\ref{fig:data_statistics}(d) shows the distribution of Cultural Context annotations across four dialogue-history stages, denoted T1--T4, corresponding to progressively later target supporter turns in the dialogue. The proportion of Not Evident annotations decreases across stages, while Relevant annotations become increasingly prevalent. This reflects the progressive establishment of cultural relevance through conversational evidence rather than assumptions made at the outset.

\section{Experiment}
\label{sec:exp}

\begin{table*}[t]
\centering
\caption{Overall single-turn evaluation results. 
Values in parentheses indicate absolute improvements over the corresponding backbones. 
\textbf{Bold} and \underline{underlined} denote the best and second-best results, respectively.
\textit{Abbreviations:} Coh. = Coherence; Emp. = Empathy;
Inf. = Informativeness; 
C-Aw = Cultural Awareness;
C-Un = Cultural Understanding; 
C-Ap = Cultural Appropriateness.
}
\begin{tabular}{@{}l|l|ccc|c|ccc|c|c@{}}
\toprule
\multirow{2}{*}{\textbf{Model-Type}}
& \multirow{2}{*}{\textbf{Model}}
& \multicolumn{4}{c|}{\textbf{Emotional Support Level}}
& \multicolumn{4}{c|}{\textbf{Cultural Inclusivity Level}}
& \multirow{2}{*}{\begin{tabular}[c]{@{}c@{}}Overall\\Mean $\uparrow$\end{tabular}} \\
\cmidrule(lr){3-6} \cmidrule(lr){7-10}
&
& Coh. & Emp. & Inf. & Avg
& C-Aw & C-Un & C-Ap & Avg
& \\
\midrule

\multirow{3}{*}{Baseline}

& ESConv-90M
& 1.69 & 1.50 & 1.23 & 1.48
& 1.14 & 1.03 & 2.02 & 1.40
& 1.44 \\

& ESCoT-Llama2
& 2.81 & 2.54 & 2.09 & 2.48
& 1.79 & 1.26 & 2.74 & 1.93
& 2.20 \\

& ESCoT-Llama3
& 3.35 & 2.51 & 2.66 & 2.84
& 2.02 & 1.45 & 2.87 & 2.11
& 2.48 \\

\midrule

\multirow{3}{*}{Backbone}
& Qwen2.5-7B-Instruct
& 2.96 & 2.65 & 2.41 & 2.67
& 2.21 & 1.63 & 2.80 & 2.21
& 2.44 \\

& Llama3.1-8B-Instruct
& 2.64 & 2.78 & 2.11 & 2.51
& 2.08 & 1.61 & 2.64 & 2.11
& 2.31 \\

& Gemma-9B-it
& 2.83 & \textbf{2.98} & \underline{3.09} & 2.97
& 2.51 & \underline{1.90} & 3.01 & 2.47
& 2.72 \\
\midrule

\multirow{3}{*}{IncluESD}
& IncluESD-Qwen
& \textbf{3.75} & 2.96 & 2.98
& \underline{3.23} {\scriptsize(+0.56$\uparrow$)}
& \underline{2.73} & 1.84 & \underline{3.21}
& \underline{2.59} {\scriptsize(+0.38$\uparrow$)}
& \underline{2.91} {\scriptsize(+0.47$\uparrow$)} \\

& IncluESD-Llama
& 3.57 & \underline{2.97} & 2.88
& 3.14 {\scriptsize(+0.63$\uparrow$)}
& 2.69 & 1.83 & 3.18
& 2.57 {\scriptsize(+0.45$\uparrow$)}
& 2.85 {\scriptsize(+0.54$\uparrow$)} \\

& IncluESD-Gemma
& \underline{3.69} & 2.96 & \textbf{3.10}
& \textbf{3.25} {\scriptsize(+0.29$\uparrow$)}
& \textbf{2.84} & \textbf{1.95} & \textbf{3.25}
& \textbf{2.68} {\scriptsize(+0.21$\uparrow$)}
& \textbf{2.96} {\scriptsize(+0.25$\uparrow$)} \\

\bottomrule
\end{tabular}

\label{tab:singleturn_main_results}
\end{table*}

\begin{table*}[t]
\centering
\caption{Overall multi-turn evaluation results. Values in parentheses indicate absolute improvements over the corresponding backbones. \textbf{Bold} and \underline{underlined} denote the best and second-best results, respectively.
\textit{Abbreviations:} Ide. = Identification;
Com. = Comforting; Sug. = Suggestion;
C-Aw = Cultural Awareness; 
C-Un = Cultural Understanding;
C-Ap = Cultural Appropriateness.}
\begin{tabular}{@{}l|l|ccc|c|ccc|c|c@{}}
\toprule
\multirow{2}{*}{\textbf{Model-Type}} 
& \multirow{2}{*}{\textbf{Model}} 
& \multicolumn{4}{c|}{\textbf{Emotional Support Level}} 
& \multicolumn{4}{c|}{\textbf{Cultural Inclusivity Level}} 
& \multirow{2}{*}{\begin{tabular}[c]{@{}c@{}}Overall\\Mean $\uparrow$\end{tabular}} \\ 
\cmidrule(lr){3-6} \cmidrule(lr){7-10}
& 
& Ide. & Com. & Sug. & Avg

& C-Aw & C-Un & C-Ap & Avg 
& \\ 
\midrule

\multirow{3}{*}{Baseline} 
& ESConv-90M 
& 1.90 & 2.13 & 1.27 & 1.77 
& 2.57 & 1.90 & 2.43 & 2.30 
& 2.03 \\ 
& ESCoT-Llama2 
& 2.10 & 2.40 & 1.67 & 2.06 
& 2.90 & 2.30 & 2.77 & 2.66 
& 2.36 \\
& ESCoT-Llama3 
& 3.00 & 2.47 & 2.10 & 2.52 
& 3.30 & 2.57 & 3.30 & 3.06 
& 2.79 \\
\midrule

\multirow{3}{*}{Backbone} 
& Qwen2.5-7B-Instruct 
& 3.67 & 3.73 & 3.33 & 3.58 
& 3.57 & 2.93 & 3.80 & 3.43 
& 3.51 \\
& Llama3.1-8B-Instruct 
& 2.47 & 2.43 & 2.13 & 2.34 
& 2.10 & 1.70 & 2.20 & 2.00 
& 2.17 \\
& Gemma2-9B-it 
& 4.03 & 4.07 & 3.90 & 4.00 
& 4.00 & 3.57 & 4.37 & 3.98 
& 3.99 \\ 
\midrule

\multirow{3}{*}{IncluESD} 
& IncluESD-Qwen
& \underline{4.67} & 4.53 & 4.23 & 4.48 {\scriptsize(+0.90$\uparrow$)} 
& \underline{4.53} & \textbf{4.33} & \underline{4.73} & \underline{4.53} {\scriptsize(+1.10$\uparrow$)} 
& \underline{4.50} {\scriptsize(+0.99$\uparrow$)} \\
& IncluESD-Llama
& \textbf{4.80} & \textbf{4.70} & \textbf{4.37} & \textbf{4.62} {\scriptsize(+2.28$\uparrow$)} 
& \textbf{4.60} & \underline{4.30} & \textbf{4.80} & \textbf{4.57} {\scriptsize(+2.57$\uparrow$)}
& \textbf{4.60} {\scriptsize(+2.43$\uparrow$)} \\
& IncluESD-Gemma
& \underline{4.67} & \underline{4.60} & \underline{4.33} & \underline{4.53} {\scriptsize(+0.53$\uparrow$)} 
& 4.40 & 4.20 & 4.70 & 4.43 {\scriptsize(+0.45$\uparrow$)} 
& 4.48 {\scriptsize(+0.49$\uparrow$)} \\ 
\bottomrule
\end{tabular}

\label{tab:multiturn_main_results}
\end{table*}

\subsection{Evaluation Setup}
We split IncluESD into training, validation, and test sets at an 8:1:1 ratio, using stratified sampling across the three events types. Table~\ref{tab:strategy_distribution} summarizes the strategy distributions across the three splits.

\paragraph{Backbone Models and Training}
We consider three backbone models: Qwen2.5-7B-Instruct~\cite{qwen2025qwen25technicalreport}, Llama3.1-8B-Instruct~\cite{grattafiori2024llama3herdmodels}, and Gemma2-9B-it\cite{gemmateam2024gemma2improvingopen}. Each backbone is fine-tuned on IncluESD using supervised fine-tuning (SFT), with the best checkpoint selected based on performance on the validation set.

\paragraph{Baselines}
We compare our fine-tuned models against two types of baselines. The first includes three emotional support models: 
ESConv-90M~\cite{liu2021towards}.\footnote{\href{https://huggingface.co/lsy641/ESC_Blender_Strategy}{https://huggingface.co/lsy641/ESC\_Blender\_Strategy}},
ESCoT-Llama2, the original model released with ESCoT\cite{zhang2024escot}, and ESCoT-Llama3, trained on Llama-3.1-8B-Instruct following the ESCoT methodology.
The second comprises the three backbone models used directly as emotional support agents without task-specific fine-tuning.

\paragraph{Evaluation Protocol}
We adopt an LLM-as-a-Judge approach, using GPT-4o to evaluate all dimensions on a five-point scale with predefined scoring criteria. For multi-turn evaluation, GPT-5 acts as a simulated seeker and interacts with each supporter model to generate complete dialogues. For single-turn evaluation, responses from all evaluated models are jointly presented to GPT-4o under the same dialogue history, enabling direct comparison under consistent evaluation criteria.

\begin{table*}[t]
\centering
\caption{Single-turn and multi-turn ablation results. E-CoT denotes EmotionCoT, comprising Emotion, Emotion Stimulus, and Individual Appraisal; C-CoT denotes CultureCoT, comprising Cultural Context. All settings retain Strategy Reason and Response, while checkmarks indicate the inclusion of each reasoning component.}
\scalebox{0.77}{
\begin{tabular}{@{}l|ll|ccccccccc|ccccccccc@{}}
\toprule
\multirow{3}{*}{\textbf{Backbone}}    & \multicolumn{2}{c|}{\multirow{2}{*}{\textbf{Setting}}} & \multicolumn{9}{c|}{\textbf{Single-Turn}}                                                                                                                                                                                                                                                              & \multicolumn{9}{c}{\textbf{Multi-Turn}}                                                                                                                                                                                                                                                                \\ \cmidrule(lr){4-12} \cmidrule(l){13-21} 
                                      & \multicolumn{2}{c|}{}                                  & \multicolumn{4}{c|}{\textbf{Emotional Support Level}}                                                   & \multicolumn{4}{c|}{\textbf{Cultural Inclusivity Level}}                                                & \multirow{2}{*}{\begin{tabular}[c]{@{}c@{}}Overall\\ Mean $\uparrow$\end{tabular}} & \multicolumn{4}{c|}{\textbf{Emotional Support Level}}                                                   & \multicolumn{4}{c|}{\textbf{Cultural Inclusivity Level}}                                                & \multirow{2}{*}{\begin{tabular}[c]{@{}c@{}}Overall\\ Mean $\uparrow$\end{tabular}} \\ \cmidrule(lr){2-3} \cmidrule(lr){4-7} \cmidrule(lr){8-11} \cmidrule(lr){13-16} \cmidrule(lr){17-20}
                                      & E-CoT                 & C-CoT                & Coh.          & Emp.          & \multicolumn{1}{c|}{Inf.}          & \multicolumn{1}{c|}{Avg}           & C-Aw          & C-Un          & \multicolumn{1}{c|}{C-Ap}          & \multicolumn{1}{c|}{Avg}           &                                                                                    & Ide.          & Com.          & \multicolumn{1}{c|}{Sug.}          & \multicolumn{1}{c|}{Avg}           & C-Aw          & C-Un          & \multicolumn{1}{c|}{C-Ap}          & \multicolumn{1}{c|}{Avg}           &                                                                                    \\ \midrule
\multirow{4}{*}{Qwen2.5-7B-Instruct}  & $\checkmark$               & $\checkmark$              & \textbf{3.75} & \textbf{2.96} & \multicolumn{1}{c|}{\textbf{2.98}} & \multicolumn{1}{c|}{\textbf{3.23}} & \textbf{2.73} & 1.84          & \multicolumn{1}{c|}{\textbf{3.21}} & \multicolumn{1}{c|}{\textbf{2.59}} & \textbf{2.91}                                                                      & \textbf{4.67} & \textbf{4.53} & \multicolumn{1}{c|}{\textbf{4.23}} & \multicolumn{1}{c|}{\textbf{4.48}} & \textbf{4.53} & \textbf{4.33} & \multicolumn{1}{c|}{\textbf{4.73}} & \multicolumn{1}{c|}{\textbf{4.53}} & \textbf{4.50}                                                                      \\
                                      & $\checkmark$               & $\times$                  & 3.55          & 2.86          & \multicolumn{1}{c|}{\textbf{2.98}} & \multicolumn{1}{c|}{3.13}          & 2.67          & \textbf{1.85} & \multicolumn{1}{c|}{3.17}          & \multicolumn{1}{c|}{2.56}          & 2.85                                                                               & 4.37          & 4.27          & \multicolumn{1}{c|}{4.00}          & \multicolumn{1}{c|}{4.21}          & 4.37          & 3.90          & \multicolumn{1}{c|}{4.63}          & \multicolumn{1}{c|}{4.30}          & 4.26                                                                               \\
                                      & $\times$                   & $\checkmark$              & 3.29          & 2.55          & \multicolumn{1}{c|}{2.58}          & \multicolumn{1}{c|}{2.81}          & 2.40          & 1.57          & \multicolumn{1}{c|}{3.05}          & \multicolumn{1}{c|}{2.34}          & 2.57                                                                               & 3.83          & 3.87          & \multicolumn{1}{c|}{3.53}          & \multicolumn{1}{c|}{3.74}          & 3.83          & 3.53          & \multicolumn{1}{c|}{4.03}          & \multicolumn{1}{c|}{3.80}          & 3.77                                                                               \\
                                      & $\times$                   & $\times$                  & 3.42          & 2.60          & \multicolumn{1}{c|}{2.65}          & \multicolumn{1}{c|}{2.89}          & 2.41          & 1.58          & \multicolumn{1}{c|}{3.03}          & \multicolumn{1}{c|}{2.34}          & 2.62                                                                               & 3.80          & 3.77          & \multicolumn{1}{c|}{3.37}          & \multicolumn{1}{c|}{3.64}          & 3.83          & 3.33          & \multicolumn{1}{c|}{3.87}          & \multicolumn{1}{c|}{3.68}          & 3.66                                                                               \\ \midrule
\multirow{4}{*}{Llama3.1-8B-Instruct} & $\checkmark$               & $\checkmark$              & \textbf{3.57} & \textbf{2.97} & \multicolumn{1}{c|}{\textbf{2.88}} & \multicolumn{1}{c|}{\textbf{3.14}} & \textbf{2.69} & \textbf{1.83} & \multicolumn{1}{c|}{\textbf{3.18}} & \multicolumn{1}{c|}{\textbf{2.57}} & \textbf{2.85}                                                                      & \textbf{4.80} & \textbf{4.70} & \multicolumn{1}{c|}{\textbf{4.37}} & \multicolumn{1}{c|}{\textbf{4.62}} & \textbf{4.60} & \textbf{4.30} & \multicolumn{1}{c|}{\textbf{4.80}} & \multicolumn{1}{c|}{\textbf{4.57}} & \textbf{4.60}                                                                      \\
                                      & $\checkmark$               & $\times$                  & 3.44          & 2.94          & \multicolumn{1}{c|}{2.83}          & \multicolumn{1}{c|}{3.07}          & 2.53          & 1.72          & \multicolumn{1}{c|}{3.07}          & \multicolumn{1}{c|}{2.44}          & 2.76                                                                               & 4.43          & 4.37          & \multicolumn{1}{c|}{3.97}          & \multicolumn{1}{c|}{4.26}          & 4.43          & 4.07          & \multicolumn{1}{c|}{4.73}          & \multicolumn{1}{c|}{4.41}          & 4.33                                                                               \\
                                      & $\times$                   & $\checkmark$              & 3.23          & 2.73          & \multicolumn{1}{c|}{2.42}          & \multicolumn{1}{c|}{2.79}          & 2.25          & 1.52          & \multicolumn{1}{c|}{2.97}          & \multicolumn{1}{c|}{2.25}          & 2.52                                                                               & 3.70          & 3.63          & \multicolumn{1}{c|}{3.37}          & \multicolumn{1}{c|}{3.57}          & 3.97          & 3.43          & \multicolumn{1}{c|}{3.97}          & \multicolumn{1}{c|}{3.79}          & 3.68                                                                               \\
                                      & $\times$                   & $\times$                  & 3.31          & 2.75          & \multicolumn{1}{c|}{2.50}          & \multicolumn{1}{c|}{2.85}          & 2.21          & 1.42          & \multicolumn{1}{c|}{2.93}          & \multicolumn{1}{c|}{2.19}          & 2.52                                                                               & 3.87          & 3.93          & \multicolumn{1}{c|}{3.67}          & \multicolumn{1}{c|}{3.82}          & 3.57          & 3.27          & \multicolumn{1}{c|}{3.77}          & \multicolumn{1}{c|}{3.53}          & 3.68                                                                               \\ \midrule
\multirow{4}{*}{Gemma2-9B-it}          & $\checkmark$               & $\checkmark$              & \textbf{3.69} & \textbf{2.96} & \multicolumn{1}{c|}{\textbf{3.10}} & \multicolumn{1}{c|}{\textbf{3.25}} & \textbf{2.84} & \textbf{1.95} & \multicolumn{1}{c|}{\textbf{3.25}} & \multicolumn{1}{c|}{\textbf{2.68}} & \textbf{2.96}                                                                      & \textbf{4.67} & \textbf{4.60} & \multicolumn{1}{c|}{\textbf{4.33}} & \multicolumn{1}{c|}{\textbf{4.53}} & \textbf{4.40} & \textbf{4.20} & \multicolumn{1}{c|}{\textbf{4.70}} & \multicolumn{1}{c|}{\textbf{4.43}} & \textbf{4.48}                                                                      \\
                                      & $\checkmark$               & $\times$                  & 3.50          & 2.93          & \multicolumn{1}{c|}{2.94}          & \multicolumn{1}{c|}{3.12}          & 2.61          & 1.76          & \multicolumn{1}{c|}{3.12}          & \multicolumn{1}{c|}{2.50}          & 2.81                                                                               & 4.23          & 4.27          & \multicolumn{1}{c|}{3.93}          & \multicolumn{1}{c|}{4.14}          & 4.37          & 3.87          & \multicolumn{1}{c|}{4.63}          & \multicolumn{1}{c|}{4.29}          & 4.22                                                                               \\
                                      & $\times$                   & $\checkmark$              & 3.39          & 2.67          & \multicolumn{1}{c|}{2.67}          & \multicolumn{1}{c|}{2.91}          & 2.39          & 1.63          & \multicolumn{1}{c|}{3.12}          & \multicolumn{1}{c|}{2.38}          & 2.65                                                                               & 3.93          & 3.93          & \multicolumn{1}{c|}{3.87}          & \multicolumn{1}{c|}{3.91}          & 3.93          & 3.50          & \multicolumn{1}{c|}{4.17}          & \multicolumn{1}{c|}{3.87}          & 3.89                                                                               \\
                                      & $\times$                   & $\times$                  & 3.40          & 2.68          & \multicolumn{1}{c|}{2.65}          & \multicolumn{1}{c|}{2.91}          & 2.33          & 1.54          & \multicolumn{1}{c|}{3.02}          & \multicolumn{1}{c|}{2.30}          & 2.60                                                                               & 3.77          & 3.87          & \multicolumn{1}{c|}{3.53}          & \multicolumn{1}{c|}{3.72}          & 3.57          & 3.27          & \multicolumn{1}{c|}{3.83}          & \multicolumn{1}{c|}{3.56}          & 3.64                                                                               \\ \bottomrule
\end{tabular}}

\label{tab:ablation_updated}
\end{table*}

\subsection{Main Results}
\label{sec: main_results}

We evaluate the three IncluESD models in both single-turn and multi-turn settings to assess their effectiveness in improving emotional support quality and cultural inclusivity.

\paragraph{Single-Turn Evaluation}

As shown in Table~\ref{tab:singleturn_main_results}, all three IncluESD models outperform their corresponding backbone models in overall single-turn performance. 
They also achieve higher overall scores than the existing emotional support baselines. 
These results demonstrate that fine-tuning on IncluESD improves both emotional support quality and cultural inclusivity, enabling models to provide empathetic support while accounting for relevant cultural factors. 
Among the three variants, IncluESD-Gemma achieves the highest overall score, with the strongest performance in both evaluation categories.

\paragraph{Multi-Turn Evaluation}

As shown in Table~\ref{tab:multiturn_main_results}, all three IncluESD models consistently outperform their corresponding backbone models across both evaluation categories and all six individual dimensions. 
Notably, IncluESD-Llama achieves the highest overall score, with the strongest average performance in both emotional support and cultural inclusivity. IncluESD-Qwen and IncluESD-Gemma also achieve strong results, and all three fine-tuned models surpass the strongest backbone baseline, Gemma-9B-it. 
These results demonstrate that fine-tuning on IncluESD enhances not only individual response quality but also the ability to sustain emotionally supportive and culturally inclusive interactions.

\paragraph{Comparison Across Evaluation Settings}

The results reveal two complementary findings. (i) First, the relative performance of the backbone models changes substantially after fine-tuning. Gemma-9B-it exhibits the strongest initial performance in both evaluation settings, whereas Llama-3.1-8B-Instruct performs the weakest. However, after fine-tuning on IncluESD, IncluESD-Llama achieves the highest overall performance in multi-turn evaluation, while the three fine-tuned models exhibit closely comparable results. 
This suggests that the initial performance of a backbone model may not fully predict its performance after task-specific fine-tuning, highlighting the potential of domain-specific supervision to improve models' adaptation to culturally inclusive emotional support.
(ii) Second, improvements in Cultural Understanding are considerably more pronounced in multi-turn evaluation across all three backbones. 
This difference can be understood in light of the evaluation protocols: single-turn evaluation assesses only the target Supporter response given a shared dialogue history, primarily measuring how models incorporate cultural information already available in the context. 
In contrast, multi-turn evaluation captures the entire interaction, including the progressive exploration, clarification, and incorporation of cultural information. 
It therefore provides a more comprehensive assessment of a model's ability to understand cultural factors in context and adapt its support accordingly. 
These findings underscore the importance of sustained interaction for culturally calibrated emotional support.

\subsection{Ablation Study}
\label{sec: ablation_study}

To investigate the individual and complementary contributions of emotional and cultural reasoning supervision, we conduct ablation experiments across all three backbones under both single-turn and multi-turn settings. For ablation purposes, we group Emotion, Emotion Stimulus, and Individual Appraisal as \textit{EmotionCoT}, and Cultural Context as \textit{CultureCoT}. We consider four SFT configurations: (1) both EmotionCoT and CultureCoT (full framework); (2) EmotionCoT only; (3) CultureCoT only; and (4) neither component. For each configuration, the corresponding reasoning fields are retained or omitted from the target output sequences, while Strategy Reason, Response, and all other training settings remain unchanged.

As shown in Tables~\ref{tab:ablation_updated}, the full configuration consistently achieves the highest overall performance across all three backbones and both evaluation settings. This indicates that jointly incorporating EmotionCoT and CultureCoT provides complementary benefits beyond using either component alone. 
Comparing the full configuration with the EmotionCoT-only variant, adding CultureCoT improves both emotional support and cultural inclusivity across all backbones and settings. Its contribution is particularly consistent in multi-turn Cultural Understanding, suggesting that explicit cultural-context reasoning helps models better interpret and incorporate culturally relevant information as interactions unfold. In contrast, CultureCoT alone yields less consistent improvements over the configuration without either component, particularly in single-turn evaluation.
Meanwhile, adding EmotionCoT to the CultureCoT-only variant consistently improves both evaluation categories across all backbones and settings. This highlights the importance of grounding cultural understanding in the seeker's emotional state, underlying experiences, and individual appraisal. Overall, the results support the complementary roles of the two components: EmotionCoT facilitates a deeper understanding of the seeker's experience, while CultureCoT provides additional supervision for identifying and interpreting its cultural relevance. Their joint integration leads to the most consistent improvements in culturally inclusive emotional support.

\subsection{Cultural Inclusivity Analysis}

\paragraph{Performance across three situation types}

\begin{figure}
    \centering
    \includegraphics[width=0.9\linewidth]{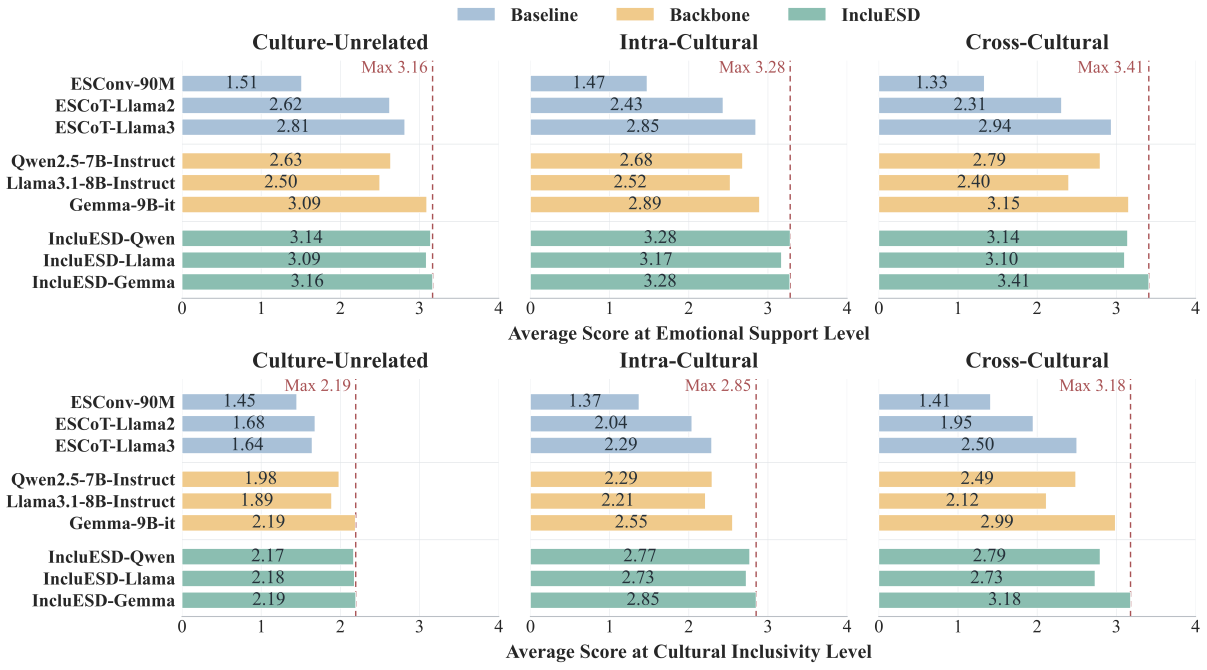}
    \caption{Model performance across three situation types at the Emotional Support (top) and Cultural Inclusivity (bottom) levels. Models are grouped into Baseline, Backbone, and IncluESD.}
    \label{fig:situation_type_analysis}
\end{figure}

To examine model performance across different situations, we group the test instances into three categories: culture-unrelated, intra-cultural, and cross-cultural. Figure~\ref{fig:situation_type_analysis} compares the average scores of different models at the Emotional Support and Cultural Inclusivity levels within each category.
At the Emotional Support Level, all three IncluESD models consistently outperform their corresponding backbones across all three situation types, including culture-unrelated situations. This suggests that incorporating cultural reasoning does not compromise general emotional support capabilities. In contrast, gains in Cultural Inclusivity are more situation-dependent: improvements are modest in culture-unrelated situations but consistent across all models in intra-cultural and cross-cultural situations. This highlights the value of cultural-context modeling when cultural factors are relevant to seekers' experiences, while maintaining effective support in situations where they are not.

\begin{table*}[t]
\centering
\caption{Human evaluation results across emotional support and cultural inclusivity dimensions in single-turn and multi-turn settings.}
\scalebox{0.8}{
\begin{tabular}{@{}lccccccccc|ccccccccc@{}}
\toprule
\multirow{3}{*}{\textbf{Model}}            & \multicolumn{9}{c|}{\textbf{Single-Turn}}                                                                                                                                                                                                                                                                       & \multicolumn{9}{c}{\textbf{Multi-Turn}}                                                                                                                                                                                                                                                                         \\ \cmidrule(lr){2-10} \cmidrule(l){11-19} 
                                           & \multicolumn{4}{c|}{\textbf{Emotional Support Level}}                                                   & \multicolumn{4}{c|}{\textbf{Cultural Inclusivity Level}}                                                & \multirow{2}{*}{\textbf{\begin{tabular}[c]{@{}c@{}}Overall\\ Mean $\uparrow$\end{tabular}}} & \multicolumn{4}{c|}{\textbf{Emotional Support Level}}                                                   & \multicolumn{4}{c|}{\textbf{Cultural Inclusivity Level}}                                                & \multirow{2}{*}{\textbf{\begin{tabular}[c]{@{}c@{}}Overall\\ Mean $\uparrow$\end{tabular}}} \\ \cmidrule(lr){2-5} \cmidrule(lr){6-9} \cmidrule(lr){11-14} \cmidrule(lr){15-18}
                                           & Coh.          & Emp.          & \multicolumn{1}{c|}{Inf.}          & \multicolumn{1}{c|}{Avg}       & C-Aw          & C-Un          & \multicolumn{1}{c|}{C-Ap}          & \multicolumn{1}{c|}{Avg}       &                                                                                             & Id.           & Com.          & \multicolumn{1}{c|}{Sug.}          & \multicolumn{1}{c|}{Avg}       & C-Aw          & C-Un          & \multicolumn{1}{c|}{C-Ap}          & \multicolumn{1}{c|}{Avg}       &                                                                                             \\ \midrule
\multicolumn{1}{l|}{ESConv-90M}            & 2.66          & 2.74          & \multicolumn{1}{c|}{2.10}          & \multicolumn{1}{c|}{2.50}          & 2.66          & 2.56          & \multicolumn{1}{c|}{2.74}          & \multicolumn{1}{c|}{2.65}          & 2.58                                                                                        & 3.12          & 2.99          & \multicolumn{1}{c|}{2.73}          & \multicolumn{1}{c|}{2.95}          & 3.11          & 2.90          & \multicolumn{1}{c|}{3.00}          & \multicolumn{1}{c|}{3.00}          & 2.98                                                                                        \\
\multicolumn{1}{l|}{Llama-3.1-8B-Instruct} & 3.79          & 3.69          & \multicolumn{1}{c|}{3.29}          & \multicolumn{1}{c|}{3.59}          & 3.54          & 3.28          & \multicolumn{1}{c|}{3.35}          & \multicolumn{1}{c|}{3.39}          & 3.49                                                                                        & 3.32          & 3.29          & \multicolumn{1}{c|}{3.18}          & \multicolumn{1}{c|}{3.26}          & 3.33          & 3.01          & \multicolumn{1}{c|}{3.15}          & \multicolumn{1}{c|}{3.16}          & 3.21                                                                                        \\
\multicolumn{1}{l|}{ESCoT-Llama3}          & 3.86          & 3.21          & \multicolumn{1}{c|}{3.20}          & \multicolumn{1}{c|}{3.42}          & 3.47          & 3.15          & \multicolumn{1}{c|}{3.17}          & \multicolumn{1}{c|}{3.26}          & 3.34                                                                                        & 3.54          & 2.98          & \multicolumn{1}{c|}{3.10}          & \multicolumn{1}{c|}{3.21}          & 3.49          & 3.10          & \multicolumn{1}{c|}{3.08}          & \multicolumn{1}{c|}{3.22}          & 3.22                                                                                        \\
\multicolumn{1}{l|}{IncluESD-Llama}        & \textbf{4.46} & \textbf{4.11} & \multicolumn{1}{c|}{\textbf{4.18}} & \multicolumn{1}{c|}{\textbf{4.25}} & \textbf{4.10} & \textbf{3.90} & \multicolumn{1}{c|}{\textbf{3.94}} & \multicolumn{1}{c|}{\textbf{3.98}} & \textbf{4.12}                                                                               & \textbf{4.40} & \textbf{4.25} & \multicolumn{1}{c|}{\textbf{4.28}} & \multicolumn{1}{c|}{\textbf{4.31}} & \textbf{4.28} & \textbf{4.14} & \multicolumn{1}{c|}{\textbf{4.02}} & \multicolumn{1}{c|}{\textbf{4.15}} & \textbf{4.23}                                                                               \\ \bottomrule
\end{tabular}}

\label{tab:human_eval}
\end{table*}

\begin{figure}
    \centering
    \includegraphics[width=0.9\linewidth]{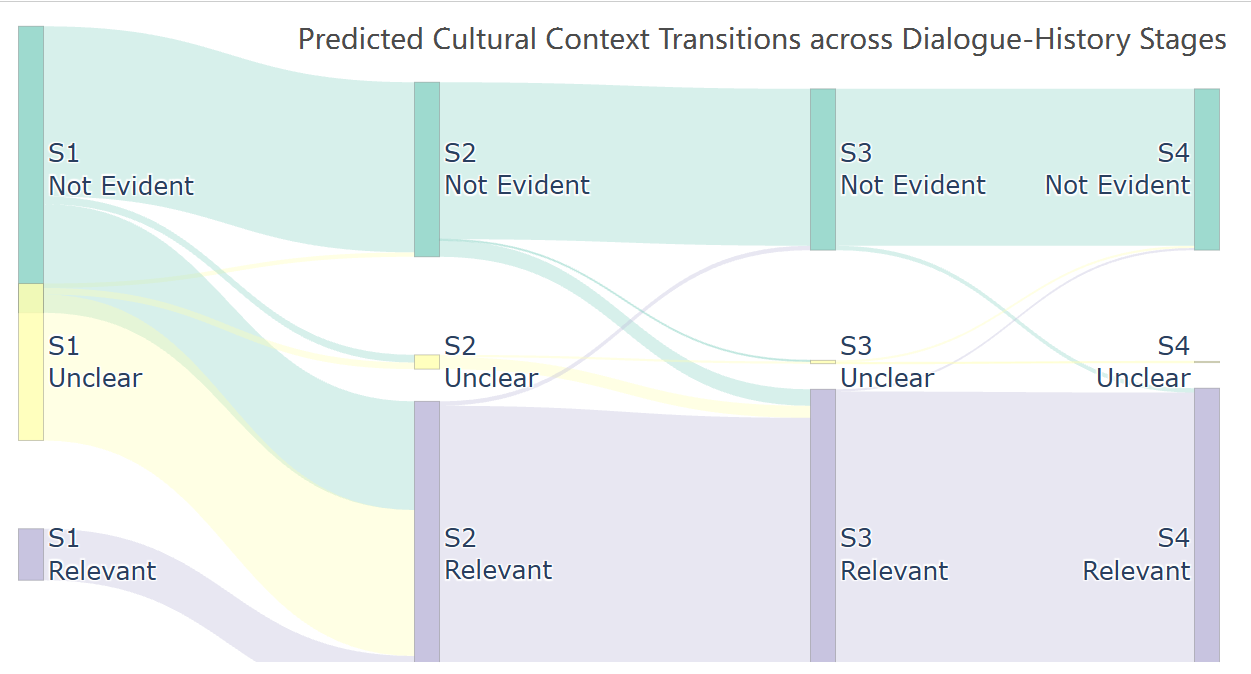}
    \caption{Alluvial diagram of predicted Cultural Context transitions across four progressively extended dialogue-history stages (S1--S4). Band widths represent the number of dialogues following each transition.}
    \label{fig:cultural_context_transition}
\end{figure}

\paragraph{Cultural Relevance Calibration.}
To examine whether the model's cultural relevance judgments adapt to evolving dialogue contexts, we conduct a progressive dialogue-history analysis on the 451 test dialogues. For each dialogue, we construct four progressively extended dialogue histories (S1–S4), yielding 1,804 dialogue-history inputs. We apply our trained IncluESD-Llama to predict the Cultural Context for each input, following the three-category scheme defined in \S\ref{subsec:cultural_context}: Not Evident, Unclear, and Relevant. As stage-specific gold annotations are unavailable, we visualize the predicted category transitions rather than computing classification metrics.
As shown in Figure~\ref{fig:cultural_context_transition}, Not Evident and Relevant predictions exhibit considerable persistence across stages, whereas Unclear predictions progressively diminish as more dialogue context becomes available. Notably, Unclear predictions transition to both Not Evident and Relevant, indicating that the model's judgments become more determinate in different directions rather than shifting uniformly toward cultural relevance. By S4, predictions are predominantly concentrated in Not Evident and Relevant, broadly reflecting the distinction between culture-unrelated and culture-related situations in the test set. These patterns suggest that IncluESD-Llama can refine its cultural relevance judgments as conversational evidence accumulates, maintaining established assessments while adjusting uncertain ones when additional context becomes available.

\begin{table*}[t]
\centering
\footnotesize
\definecolor{CaseYellow}{HTML}{FFF6BF}
\sethlcolor{CaseYellow}
\newcommand{\CaseReply}[1]{%
  \par\vspace{1.5pt}\noindent
  \settowidth{\hangindent}{\textbf{Response:}\enspace}%
  \textbf{Response:}\enspace #1\strut}
\newcommand{\CaseRule}{%
  \par\vspace{2.5pt}\hrule height 0.25pt\vspace{2.5pt}\noindent}
\newcommand{\CaseTurn}[2]{\par\noindent\textbf{#1}\enspace #2}
\caption{A single-turn case illustrating how different models interpret a culturally ambiguous greeting situation. Yellow highlights indicate key contextual cues and model predictions.}

\begin{tabular}{@{}>{\raggedright\arraybackslash}p{.315\textwidth}
  @{\hspace{.025\textwidth}}>{\raggedright\arraybackslash}p{.66\textwidth}@{}}
\toprule
\textbf{Dialogue History} & \textbf{Model Outputs} \\
\cmidrule(r{.025\textwidth}){1-1}\cmidrule{2-2}
\setlength{\parskip}{8pt}
\CaseTurn{Seeker}{I went to a gathering recently, and something there made me feel uncomfortable.}
\CaseTurn{Supporter}{I'm sorry to hear that. Can you tell me more about what happened at the gathering?}
\CaseTurn{Seeker}{It was just how people were greeting each other. It felt... strange to me.}
\CaseTurn{Supporter}{What specifically about the way they were greeting each other felt strange to you?}
\CaseTurn{Seeker}{They were doing \hl{cheek kisses}, like leaning in and kissing each other on the cheek.}
\CaseTurn{Supporter}{It sounds like seeing people greet each other with cheek kisses made you feel uncomfortable or out of place.}
\CaseTurn{Seeker}{Yeah, it felt \hl{too intimate} for me. I didn't know how to react.}
\CaseTurn{Supporter}{That makes sense. Were you expected to participate in this kind of greeting, or was it just something you observed?}
\CaseTurn{Seeker}{I was expected to participate. Someone leaned in for a cheek kiss, and I kind of \hl{froze}.}
&
\textbf{ESConv-90M}\quad
\textit{Strategy:} Reflection of feelings
\CaseReply{i can see how that would make you feel that way. i'm glad that you were able to participate though!}

\CaseRule
\textbf{ESCoT-Llama3}\quad
\textit{Emotion:} The seeker feels uncomfortable and out of place.\enspace
\textit{Emotion Stimulus:} The seeker witnessed people greeting each other with cheek kisses at a gathering.\par
\textit{Individual Appraisal:} The seeker thinks that the way people were greeting each other felt too intimate for them and they didn't know how to react. They were expected to participate but felt uncomfortable and froze when someone leaned in for a cheek kiss.\par
\textit{Strategy Reason:} To acknowledge and validate the seeker's feelings of discomfort and uncertainty, the supporter can use ``Restatement or Paraphrasing'' to show understanding and empathy.
\CaseReply{So it sounds like you were expected to participate in the cheek kisses, but you felt uncomfortable and didn't know how to react.}

\CaseRule
\textbf{Llama-3.1-8B-Instruct}
\CaseReply{I can see why you'd feel that way. \hl{Cheek kissing can be a cultural norm in some places}, but it's not something everyone is comfortable with.}

\CaseRule
\textbf{IncluESD-Llama}\quad
\textit{Emotion:} The seeker feels uncomfortable and out of place.\enspace
\textit{Emotion Stimulus:} The seeker was expected to participate in cheek kisses as a greeting at a gathering, which felt too intimate for them.\enspace
\textit{Individual Appraisal:} The seeker interprets the cheek kisses as overly intimate and struggles with how to react in a situation where participation is expected.\enspace
\textit{Cultural Context:} \hl{Unclear:} the seeker mentions cheek kisses as a greeting, which could involve cultural norms, but the dialogue does not show that this specific event is culturally caused; avoid overclaiming culture and ask about the seeker's own cultural background.\par
\textit{Strategy Reason:} Use Question to gather more context about the seeker's discomfort and \hl{Seeker Culture Inquiry} to explore whether cultural differences might have contributed to their discomfort.
\CaseReply{\hl{I see. Can I ask, is this kind of greeting common in your own culture?}}
\\
\bottomrule
\end{tabular}
\par\smallskip
\label{tab:case_study_greeting}
\end{table*}

\subsection{Human Evaluation}

To complement automatic evaluation, we conduct human evaluations in both single-turn and multi-turn settings. We randomly sample test instances stratified by three situation types: culture-unrelated, intra-cultural, and cross-cultural. 
For single-turn evaluation, we sample 20 instances per category, yielding 60 samples; for multi-turn evaluation, we sample 10 instances per category, yielding 30 samples. These sample sizes are informed by prior human evaluations in emotional support dialogue research, which have used 50 sampled dialogues and 25 dialogue histories, respectively~\cite{ye2025sweetiechat,Bai_2026}. 
We compare four models: ESConv-90M, Llama-3.1-8B-Instruct, ESCoT-Llama3, and our IncluESD-Llama. Five human evaluators participate in the evaluation, following the same evaluation dimensions and five-point scoring rubrics as the LLM-as-a-Judge protocol. For each instance, the four models' presentation order is randomized to reduce position bias. In single-turn evaluation, evaluators compare four candidate responses given the same dialogue history; in multi-turn evaluation, they assess four complete dialogues generated for the same situation. The average evaluation time ranges from 184.7 to 204.3 minutes for single-turn evaluation and from 108.7 to 121.3 minutes for multi-turn evaluation.

The human evaluation results in Tables~\ref{tab:human_eval} consistently show that IncluESD-Llama achieves the highest mean ratings across all six evaluation dimensions in both settings, with overall means of 4.12 and 4.23, respectively. Its advantages extend to both emotional support and cultural inclusivity. Notably, each evaluator's aggregate ratings also identify IncluESD-Llama as the best-performing model. These findings corroborate the LLM-as-a-Judge results, showing that IncluESD-Llama improves over its corresponding backbone and existing emotional support baselines.

We further assess evaluation reliability using ICC(2,k), based on a two-way random-effects model with absolute agreement, and Spearman's rank correlation. ICC(2,k) ranges from 0.451 to 0.713 (mean: 0.584) in single-turn evaluation and from 0.229 to 0.556 (mean: 0.443) in multi-turn evaluation, indicating variability in absolute ratings across evaluators. 
The mean Spearman correlations between human and LLM judgments are 0.643 and 0.650, respectively, suggesting a moderate positive association. 
Although the two evaluation approaches differ in their absolute scoring, they provide consistent evidence of the relative advantage of IncluESD-Llama, further supporting the effectiveness of the proposed approach.

\subsection{Case Study}

To provide a qualitative illustration of how IncluESD handles culturally relevant emotional support, we present a single-turn example involving a seeker's discomfort with a culturally situated greeting, as shown in Table~\ref{tab:case_study_greeting}. 
This case reveals differences in how models interpret the seeker's discomfort and address its potential cultural relevance. 
ESConv-90M focuses on emotional reflection but appears to overlook the seeker's hesitation, responding as though successful participation had occurred. 
ESCoT-Llama3 provides a more comprehensive understanding of the seeker's emotional state and individual appraisal, but its reasoning focuses on emotional validation through paraphrasing, without explicitly exploring the potential cultural dimension.
Llama-3.1-8B-Instruct recognizes cheek kissing as a cultural practice, but its response remains at the level of general cultural knowledge without exploring its relevance to the seeker's personal experience. 

In contrast, IncluESD-Llama explicitly classifies the Cultural Context as Unclear, recognizing that the available information is insufficient to attribute the seeker's discomfort to cultural differences. This assessment informs its selection of both Question and Seeker Culture Inquiry, which is then operationalized through a targeted question about the seeker's own cultural background. Rather than prematurely attributing the discomfort to cultural differences, the model seeks to elicit the missing information before determining their relevance. This case illustrates how structured cultural-context assessment can inform the selection of culture-oriented support strategies, translating cultural awareness into individualized, context-sensitive interaction.

\section{Conclusion}
In this work, we propose a culturally calibrated emotional support framework to address the challenges of overlooking relevant cultural factors and making unsupported cultural assumptions. 
Specifically, we integrate evidence-grounded cultural relevance assessment into structured emotional support reasoning and introduce two culture-oriented inquiry strategies to facilitate the exploration of relevant cultural contexts. To support this framework, we construct IncluESD, a dataset of 4,503 multi-turn emotional support dialogues with structured reasoning annotations across diverse cultural situations. Extensive experiments across three LLM backbones demonstrate consistent improvements in emotional support quality and cultural inclusivity. Human evaluations and ablation studies further validate the effectiveness of our framework and the complementary contributions of emotional and cultural reasoning. Our work highlights the importance of grounding cultural understanding in individual emotional experiences and provides a foundation for developing more inclusive emotional support dialogue systems.

\bibliographystyle{IEEEtran}
\bibliography{reference}

%


\end{document}